\documentclass[conference]{IEEEtran}
\usepackage[T1]{fontenc}
\usepackage[utf8]{inputenc}
\usepackage{amsmath,amssymb,booktabs,tabularx,microtype,xcolor,graphicx,cite,url,pgfplots}
\pgfplotsset{compat=1.17}
\definecolor{nnormal}{HTML}{4C566A} \definecolor{ngentle}{HTML}{5E81AC} \definecolor{npain}{HTML}{BF616A}
\newcolumntype{L}[1]{>{\hsize=#1\hsize\linewidth=\hsize\raggedright\arraybackslash}X}

\begin{document}
\title{Pain as a Common Interface Between\\Failure Models and Robot Policies}
\author{\IEEEauthorblockN{Andrey Morozov}\IEEEauthorblockA{Institute of Industrial Automation and Software Engineering\\University of Stuttgart, Germany}}
\maketitle

\begin{abstract}
The joints of robots fail in many ways: motors overheat, gears wear, cracks grow. Today a robot is prepared for each of these failures separately. For example, a thermal model predicts how hot a motor gets, and a walking controller is trained to keep this motor cool. The same controller cannot help when a gear is worn. Nature has one signal for all such problems. Pain tells a human or an animal that a part of the body is in trouble, and helps to protect this part. Inspired by this, we propose pain as a common interface between failure models and robot policies. Every failure model is translated into the same two signals for each joint: (i) dull pain says that the joint is weak and has to be protected, and (ii) sharp pain says that the present movement harms the joint and has to be stopped. In this paper we use the concept of a pain policy: any controller that gets these two signals and changes how it moves to protect the joint that hurts, while it goes on with its task. How much pain the robot accepts is a parameter, the pain tolerance. A high-level controller can change it during the mission, for example raise it in an emergency. We build pain policies for two humanoids, two four-legged robots and two arms, with reinforcement learning, imitation learning and optimization-based control. We test them in simulation with eight failure models, four of which were never part of the training. We measure how far a robot gets before its first joint fails. With a pain policy it gets 4 to 6 times as far as with a normal policy, which does not care about its joints. It also gets 1.3 to 2.5 times as far as with a careful policy, which always keeps the load on all joints low but does not know which joint is weak. Code, policies and all runs are public.
\end{abstract}

\begin{figure*}[t]
\centering
\includegraphics[width=\textwidth]{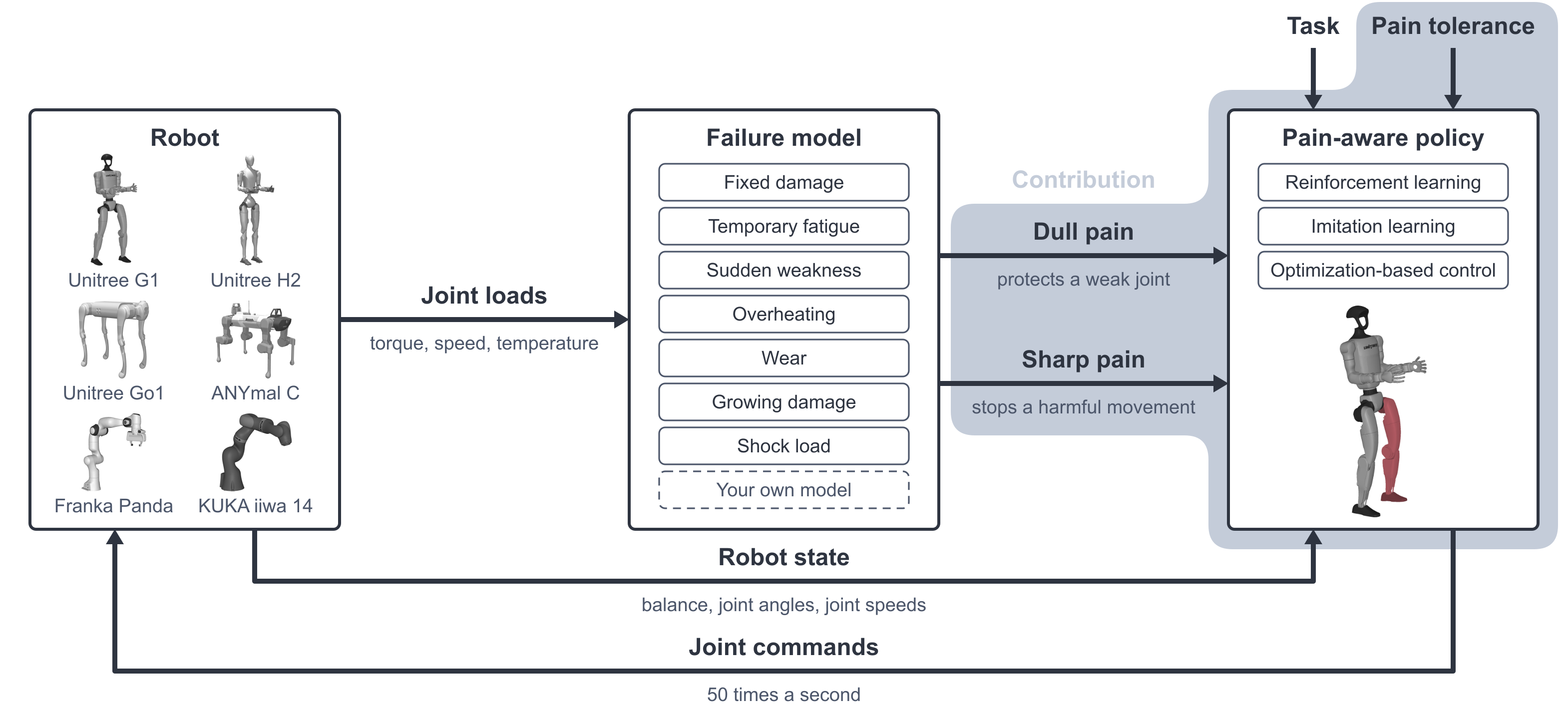}
\caption{Every failure model is translated into dull pain and sharp pain. One policy per robot gets these two signals for each joint, together with the task and the pain tolerance. It never sees the failure model. Code, policies and videos: \protect\url{https://github.com/SafeAutonomousIntelligence/pain-policy}}
\label{fig:overview}
\end{figure*}

\section{Introduction}
A robot with a hot motor or a worn gear can often go on, if it moves differently. A humanoid can put more weight on the other leg. An arm can reach the same place with another posture. To do so, the controller must know which joint needs protection, and how much.

This knowledge comes from a failure model. A thermal model, for example, computes how hot a motor is and when it will switch off. Today each controller is made for one such model. A walking policy that knows the temperature of its motors~\cite{qian,wan} does not know about worn gears. A planner that knows the remaining life of the joints~\cite{rul} does not know about heat. So a new failure model needs a new controller, and a robot with a hot motor and a worn gear at the same time needs yet another one.

People and animals do not have this problem. A sprained ankle and a tired muscle are very different, but both hurt, and in both cases we limp. Pain changes how the work is shared between the muscles, and this protects the painful part~\cite{lund,hodges}. We take over only this function. Here pain is a signal, not a feeling~\cite{sharkey}.

We put this signal between the failure models and the policy of a robot (Fig.~\ref{fig:overview}). A failure model then has to answer only one question: how much does each joint hurt? The policy has to learn only one skill: how to move when a joint hurts. It is made once for each robot. When a new failure model is added, it is translated into pain, and the policy stays as it is. Two failures in the same joint, such as damage and fatigue, are combined into one pain, and again the policy stays as it is.

The key contribution of this paper is this interface: pain, to which different failure models can be connected and in which they can be combined. In detail, we contribute
\begin{enumerate}
\item \textbf{dull pain and sharp pain}, the two signals into which a failure model is translated,
\item \textbf{pain tolerance}, a parameter with which a high-level controller decides during the mission how much pain the robot accepts,
\item \textbf{pain policies} for six robots, made with three methods, and a public test with eight failure models.
\end{enumerate}

\section{Related Work}
\textbf{Walking with a failed joint.} Many policies keep a robot on its feet after a joint is locked or loses its strength. They use random failures in the training~\cite{okamoto,limping,adapt,mask}, estimate the failure~\cite{dream,tolebi,health}, combine several experts~\cite{moe}, learn to change the actions~\cite{acl}, or find a new gait by trial and error after the damage~\cite{cully}. SG-CPG~\cite{sgcpg} shortens the steps of a weak leg by degree. Some also use the faulty leg less: DreamFLEX~\cite{dream} punishes its movement and contact, FT-WBC~\cite{ftwbc} the speed of the failed joint. The aim of these works is to go on in spite of the failure. Our aim comes earlier: protect a joint that still works, so that it does not fail.

\textbf{Heat, wear and remaining life.} Humanoids have long shifted load away from hot motors with model-based control~\cite{urata,noda,hatakeyama,jorgensen}. Recent policies get motor temperatures as input and keep a real four-legged robot walking for much longer~\cite{qian,wan}. Others adapt the gait to heat~\cite{rumble}, protect chosen joints~\cite{olaf,inami}, or lower the heat of all motors without measuring it~\cite{segas}. The latter is the best example of a policy that is always gentle. Learning with a cost of wear exists for gears~\cite{korya}, a shaft~\cite{jha} and tools~\cite{tool}. For arms, the remaining life of each joint can set its weight in the planner~\cite{rul}, and a health factor can move load to healthy joints~\cite{lihealth}. BodyFutures~\cite{body} gives one policy both the damage and the temperature of every motor. Each of these works protects the joints from the one or two quantities it was made for. We do not replace their models, we unify them: temperature, wear and remaining life can all be translated into pain, and then one policy can react to each of them.

\textbf{Fatigue.} Tired joints that hand over their work are known from arms~\cite{potkonjak,peternel}, hands~\cite{walck} and animated characters~\cite{cheema,fatigue}, and injured characters from~\cite{tao}. A small robot has learned to rest when it is hot~\cite{yoshida}. SATA~\cite{sata} gives a walking policy the fatigue of each motor, on a real robot, and calls it a kind of pain. With the parameters of the paper, this fatigue fades within about a tenth of a second. So it describes how hard a motor works at this moment, but not that a joint is worn or has worked too hard for many minutes. In our terms, it is close to sharp pain, and dull pain is missing.

\textbf{Pain in robots.} Richardson et al.~\cite{richardson} called for computational models of pain, and a pain layer for heat, pressure and wear has been suggested informally~\cite{zahid}. Most existing systems are about contact. Kuehn and Haddadin~\cite{kuehn} gave a formal definition of robot pain. An artificial skin turns pressure, speed and repetition of a contact into pain of four classes, and an impedance controller holds the arm, pulls it back or lets it go passive. We share the idea of pain as a layer between sensing and control, but their pain comes from a contact and ends with it. Ours comes from the state of the joints, stays as long as a joint is weak, and changes how the robot does its task. Others learn to expect a painful contact~\cite{sur,feng}. Pain also follows from detected faults~\cite{anshar}, serves as a signal for learning~\cite{nav}, or changes which action is chosen~\cite{social,maass}. Closest to us, Sun et al.~\cite{sun} train a real four-legged robot with a pain-inspired cost for a motor that is dead or locked. There, pain exists only as a cost in the training, and the policy has to guess the failure. In our work the policy feels the pain, by degree, for every joint, also when the joint still has its full strength.

\textbf{Outside robotics,} sharing load by health is established. Bole et al.~\cite{bole} share the load of four wheel motors by damage and heat, so that the worst one lasts longest. The same is done for power converters~\cite{andresen}, actuators~\cite{khelassi}, drones~\cite{salazar} and processors~\cite{hat}. There, load can be moved between the units by a formula. A robot can move load only by changing how it walks or reaches.

Policies with weights that can be changed at run time trade speed, energy and smoothness~\cite{amor,promo}. Our pain tolerance is such a weight, between the task and the joints.

Table~\ref{tab:sota} lists the closest works. Pain, fatigue and sparing a joint are not new. What we did not find is one graded signal per joint that is the same for different failure models, and that works with different robots and control methods.

\begin{table}[t]
\caption{Closest works: what the controller knows about each joint}\label{tab:sota}\centering\footnotesize
\setlength{\tabcolsep}{3.5pt}
\begin{tabularx}{\columnwidth}{@{}l>{\raggedright\arraybackslash}Xll@{}}\toprule
Work & Signal per joint & Robot & Real\\\midrule
Bole et al.~\cite{bole} & damage and heat & wheeled & no\\
Qian et al.~\cite{qian}, Wan et al.~\cite{wan} & temperature & A1 & yes\\
SATA~\cite{sata} & short-term fatigue & Go2 & yes\\
SG-CPG~\cite{sgcpg} & lost strength & Go2 & yes\\
Kuehn, Haddadin~\cite{kuehn} & none, pain of a contact & KUKA arm & yes\\
Sun et al.~\cite{sun} & none, pain only as cost & Go2 & yes\\
Li et al.~\cite{rul} & remaining life & UR5 & no\\
BodyFutures~\cite{body} & damage and heat & Ant & no\\
\textbf{Ours} & \textbf{pain, from any failure model} & \textbf{six robots} & \textbf{not yet}\\\bottomrule
\end{tabularx}
\end{table}

\begin{figure*}[t]
\centering
\includegraphics[width=.9\textwidth]{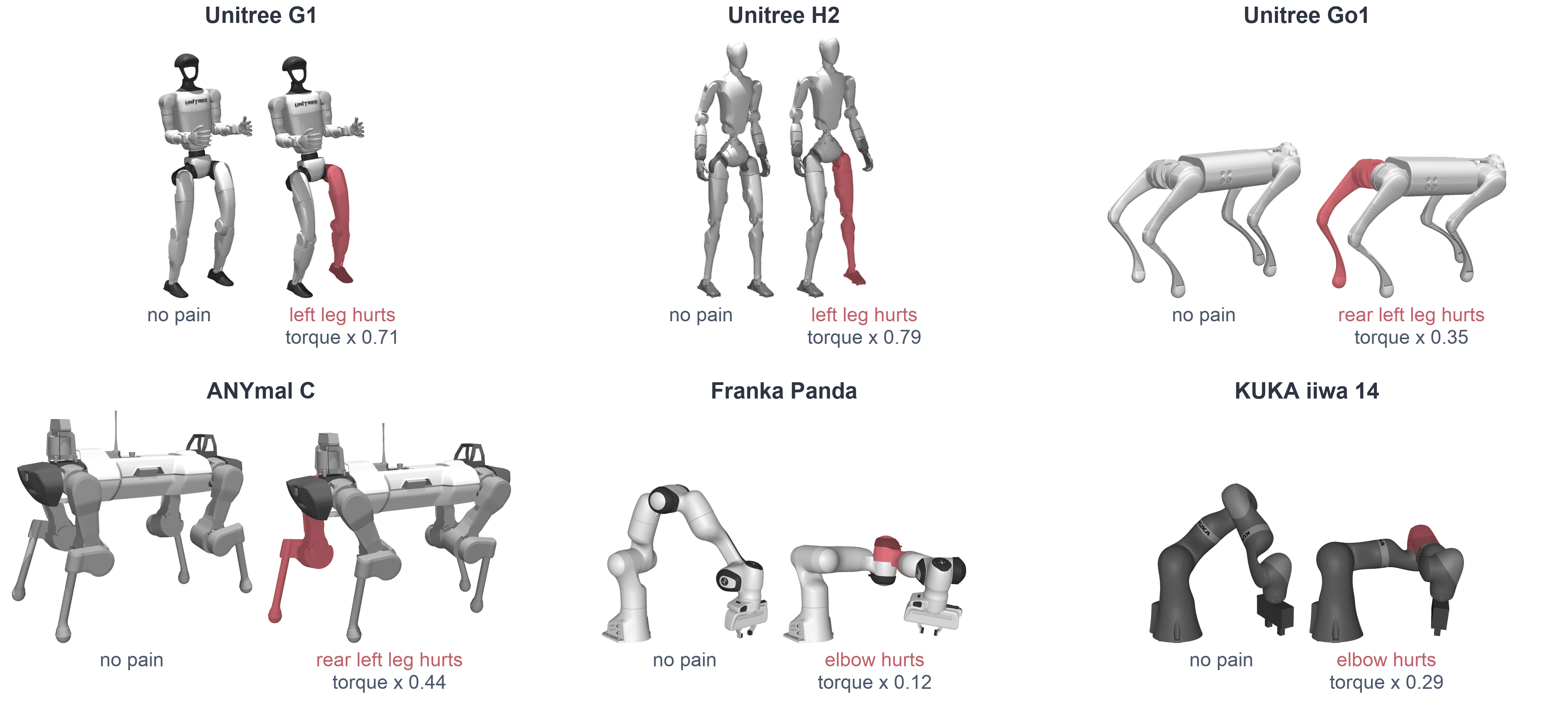}
\caption{The same task without and with pain. The number is the mean torque of the joints that hurt, relative to their torque without pain. The walking robots relieve the leg that hurts. The arms reach the same places with another posture.}
\label{fig:robots}
\end{figure*}

\section{Pain as an Interface}
This section builds the interface step by step. We first define the two pain signals of a joint, then combine several failures in one joint, then connect our eight failure models, and at the end add pain tolerance.

\subsection{Dull pain and sharp pain}
Think of a knee with a worn gear. Two things matter for the robot. The first is how weak the knee is. This changes slowly and is also true when the robot stands still. The second is whether the knee is overloaded at this moment. This changes with every step. So we use two signals.

\textbf{Dull pain} says: \emph{this joint is weak, protect it.} Every joint has a reserve, which is full when the joint is healthy and empty when it fails. The dull pain $d_j$ of joint $j$ is the share of this reserve that is already lost. It is 0 for a healthy joint and grows towards 1. It lasts as long as the joint is damaged, worn or tired.

\textbf{Sharp pain} says: \emph{this movement harms the joint, stop it.} It compares the load of the joint with what the joint can still bear. Let $\ell_j$ be the load, averaged over about half a second, where 1 is the highest load that a healthy joint should see. A joint that has lost the share $d_j$ of its reserve can bear only $1-d_j$. The sharp pain is
\begin{equation}
s_j = \frac{x_j^3}{1+x_j^3}, \qquad x_j = \frac{\ell_j}{1-d_j}. \label{eq:sharp}
\end{equation}
It is 0.5 when the load is just what the joint can still bear ($x_j=1$), about 0.1 at half of this load and about 0.9 at twice this load. The same step can therefore be painless for a healthy knee and painful for a worn one. When the load drops, sharp pain goes away within about half a second.

\subsection{Several failures in one joint}
A joint can be damaged and tired at the same time. Each failure takes its share of the reserve that the others have left. If damage takes 0.5 of the reserve and fatigue takes 0.4 of the rest, the joint keeps $0.5\cdot 0.6=0.3$, and its dull pain is 0.7. In general, for failures with the dull pains $d_j^{(1)}, d_j^{(2)}, \dots$ we get
\begin{equation}
d_j = 1-\bigl(1-d_j^{(1)}\bigr)\bigl(1-d_j^{(2)}\bigr)\cdots \label{eq:combine}
\end{equation}
Sharp pain then follows from~(\ref{eq:sharp}) with the combined $d_j$. So the policy always gets two numbers per joint, no matter how many failures act on it.

\begin{table*}[t]
\caption{Failure models and their translation into dull pain. Sharp pain follows from the load with~(\ref{eq:sharp}). $\tau$, $v$: torque and speed relative to the usual ones of the joint; $r$: rate of wear; $u$: used share of the life; $h$, $f$, $w$, $a$: states of the model; $T$: time constants}
\label{tab:models}\centering\footnotesize
\begin{tabularx}{\textwidth}{@{}lL{.95}L{1.2}L{1.05}L{.8}@{}}\toprule
Failure model & What happens & State & Dull pain & The joint fails when\\\midrule
Fixed damage & the joint wears faster & $\dot u \propto r\,10^{\,d_0/0.6}$, $d_0$ = 0.3 to 0.7 & $1-(1-d_0)(1-u)$ & $u = 1$\\
Temporary fatigue & tires, recovers with rest & $\dot f = (1-f)[\bar r-1]_+/T_1 - f/T_2$ & $1-(1-f)(1-u)$ & $u = 1$\\
Damage + fatigue & both together & as above & $1-(1-d_0)(1-f)(1-u)$ & $u = 1$\\
Sudden weakness & loses 0.5 to 0.8 of its strength after 10 to 30 s & torque limit drops & lost share & the robot falls or collides\\
Overheating$^*$ & badly cooled motor & $\dot h = (c\,\tau^2 - h)/T_h$ & $h$ & $h = 1$, motor switches off\\
Wear$^*$ & adds up with the work & $\dot w \propto \tau^4 v$ & $w$ & $w = 1$\\
Growing damage$^*$ & grows faster the larger it is; the joint sticks at times & $\dot a \propto \tau^3 v\,a^{1.5}$ & lost share of the life, from a noisy vibration signal & $a = 1$\\
Shock load$^*$ & one peak breaks the gear & remaining strength $q$ = 0.25 to 0.4 & $1-q$ & peak torque $> q$\\\bottomrule
\multicolumn{5}{@{}l}{$^*$ never part of the training of a policy}
\end{tabularx}
\end{table*}

\subsection{Connecting a failure model}
To connect a failure model, we have to answer four questions. We show them for a motor that overheats.
\begin{enumerate}
\item \emph{What describes the state of the joint?} The temperature $h$ of the motor, where 0 is cold and 1 is the limit at which the motor switches off.
\item \emph{How does the state change?} The motor heats up with the square of its torque and cools down with time.
\item \emph{How much of the reserve is lost?} This is the dull pain. Here it is the temperature $h$ itself.
\item \emph{How high is the load?} Here it is the temperature that the motor would reach in the end if it went on working like this. With~(\ref{eq:sharp}), the load gives the sharp pain.
\end{enumerate}

Table~\ref{tab:models} shows the state and the dull pain of our eight failure models, and when the joint fails. The load is computed from torque and speed in a similar way, as our public code shows. The equations follow the literature: the heat balance of a motor~\cite{qian}, the adding up of damage in gears~\cite{iso}, crack growth~\cite{paris,lewicki}, and the scatter of bearing lives~\cite{bearings}. Temporary fatigue is an abstract model of our own. We chose how strong the damage is. All failures run 3 to 30 times faster than in reality, so that hours of work fit into minutes of simulation.

The policy never sees these equations, only the pain. If the interface works, a policy should therefore also cope with a failure model that it has never met. To test this, we train our policies only with the first four models of Table~\ref{tab:models}: damage, fatigue, both together, and lost strength. The other four, marked with $^*$, appear for the first time in the experiments.

\subsection{Pain tolerance}
Pain should not always win. A robot that carries a person out of a fire should not spare its knee. Which of the two is more important, the joint or the task, is not a question for the failure model or for the walking policy. It is decided by whoever knows the mission: a planner, a mission controller or a person. We call them the high-level controller. It sets one number, the pain tolerance $\kappa \in [0,1]$, and can change it at any time during the mission. The tolerance scales the pain signals of all $n$ joints before the policy gets them:
\begin{equation}
o^{\text{pain}} = (1-0.9\,\kappa)\,[d_1,\dots,d_n,\,s_1,\dots,s_n]. \label{eq:signal}
\end{equation}
With $\kappa=0$ the policy gets the full pain, and the robot protects its joints. With $\kappa=1$ the task comes first. The factor 0.9 leaves a tenth of the signal even then, so that the robot never becomes completely numb. The tolerance changes only what the policy is told. The joint is still as weak as before.

The high-level controller does not need to know anything about joints or failures, and the policy does not need to know anything about the mission.

\begin{table}[t]
\caption{Distance to the first failure in m, mean of eight failure models. RL, IL: reinforcement, imitation learning, Opt.: optimization. Signal off: the pain policy without its pain signal}\label{tab:main}\centering\footnotesize
\begin{tabular}{@{}llrrrr@{}}\toprule
Robot & Method & Normal & Always & Pain policy, & Pain\\
 & & policy & gentle & signal off & policy\\\midrule
Unitree G1 & RL & 16 & 57 & 34 & 98\\
Unitree H2 & RL & 18 & 46 & 23 & 80\\
Unitree Go1 & RL & 27 & 87 & 60 & 109\\
ANYmal C & RL & 28 & 93 & 77 & 131\\
Franka Panda & IL & 3.4 & 4.8 & 4.9 & 12.1\\
KUKA iiwa 14 & Opt. & 3.5 & 10.8 & 10.4 & 16.1\\\bottomrule
\end{tabular}

\end{table}
\begin{table*}[t]
\setlength{\tabcolsep}{2pt}
\caption{Distance to the first failure in m for each failure model. N: normal policy, G: always gentle, P: pain policy}\label{tab:map}\centering\footnotesize
\begin{tabular*}{\textwidth}{@{\extracolsep{\fill}}lrrrrrrrrrrrrrrrrrr@{}}\toprule
 & \multicolumn{3}{c}{G1} & \multicolumn{3}{c}{H2} & \multicolumn{3}{c}{Go1} & \multicolumn{3}{c}{ANYmal C} & \multicolumn{3}{c}{Franka} & \multicolumn{3}{c}{KUKA}\\
\cmidrule(lr){2-4}\cmidrule(lr){5-7}\cmidrule(lr){8-10}\cmidrule(lr){11-13}\cmidrule(lr){14-16}\cmidrule(lr){17-19}
Failure model & N & G & P & N & G & P & N & G & P & N & G & P & N & G & P & N & G & P\\\midrule
Fixed damage & 7 & 42 & 78 & 6 & 34 & 71 & 8 & 70 & 94 & 11 & 130 & 168 & 1.6 & 3.2 & 9.8 & 1.5 & 8.8 & 14.2\\
Temporary fatigue & 15 & 69 & 83 & 9 & 73 & 86 & 20 & 155 & 147 & 24 & 165 & 169 & 4.7 & 8.4 & 16.5 & 3.3 & 14.2 & 20.6\\
Damage + fatigue & 8 & 55 & 101 & 6 & 38 & 88 & 11 & 97 & 129 & 16 & 155 & 171 & 2.1 & 4.9 & 12.8 & 2.0 & 11.0 & 16.8\\
Sudden weakness & 74 & 135 & 145 & 101 & 82 & 112 & 149 & 162 & 172 & 143 & 159 & 169 & 12.8 & 12.6 & 16.3 & 14.8 & 15.7 & 20.4\\
Overheating & 4 & 22 & 124 & 4 & 17 & 107 & 4 & 32 & 110 & 4 & 12 & 100 & 0.8 & 0.7 & 7.2 & 0.6 & 0.9 & 11.1\\
Wear & 16 & 73 & 115 & 14 & 79 & 96 & 18 & 114 & 122 & 20 & 96 & 149 & 3.5 & 6.0 & 16.0 & 3.1 & 18.6 & 21.9\\
Growing damage & 6 & 16 & 42 & 6 & 24 & 42 & 5 & 27 & 28 & 6 & 21 & 58 & 1.3 & 2.5 & 5.8 & 1.2 & 4.3 & 8.5\\
Shock load & 2 & 43 & 92 & 0 & 17 & 39 & 0 & 37 & 73 & 0 & 6 & 64 & 0.3 & 0.6 & 12.7 & 1.4 & 12.9 & 15.7\\\bottomrule
\end{tabular*}

\end{table*}

\section{Pain Policies}
The interface tells the robot which joint hurts and how much. Now we need a controller that uses it.

\emph{A pain policy is any controller that gets a pain signal for every joint and changes how it moves to protect the joint that hurts, while it goes on with its task.}

The definition does not say how the controller is made. To show this, we use three common methods.

\textbf{Reinforcement learning: Unitree G1, H2, Go1 and ANYmal C.} All four walking robots have 12 leg joints: six in each leg of the humanoids, three in each leg of the four-legged robots. The policy is a neural network with three layers (512, 256 and 128 neurons) that sets the targets of these joints 50 times per second. It gets the usual measurements, the ordered speed and the signal~(\ref{eq:signal}).

The training starts from a normal walk. The robot is rewarded for walking as ordered, and pain is subtracted from this reward. For this we first combine the two pains of a joint into one number $p_j$, and then add up the cost of all joints:
\begin{align}
p_j &= 1-(1-0.2\,d_j)(1-s_j), \nonumber\\
c &= 0.75\,(1-0.9\,\kappa)\sum_j \frac{p_j}{1-p_j}. \label{eq:cost}
\end{align}
The fraction makes little pain cheap and strong pain very expensive. The factor 0.2 makes dull pain alone count little, because no movement can remove it. It still matters, because a weak joint gets sharp pain earlier. The factor 0.75 sets how much pain counts against walking. We set the first by hand, found the second by trial, and use both for all four robots. The factor $1-0.9\,\kappa$ is the one of~(\ref{eq:signal}): a robot with more tolerance also pays less for pain.

During the training, damage, fatigue and tolerance are drawn at random and change every 5 to 15~s. In this way the robot meets many combinations of painful joints. We use PPO~\cite{ppo} in the simulator mjlab~\cite{mjlab} with 4096 robots in parallel. One training takes less than two hours on one NVIDIA RTX~4090.

There is one difficulty. The easiest way to avoid pain is not to walk. In our first trainings the robots stood still, walked in circles or let themselves fall. So each of these must cost more than the pain that it saves. Only then does the robot learn to limp.

\textbf{Imitation learning: Franka Panda.} The arm has seven joints and can reach the same place with many postures. A teacher program searches, for each target and each pain, a posture with little pain and a safe way to it. A neural network of the same size learns to copy the teacher with DAgger~\cite{dagger}.

\textbf{Optimization-based control: KUKA iiwa 14.} This arm also has seven joints, but here nothing is trained. At each new target, or when the pain changes, a search finds the posture with the lowest cost of pain and moves the arm there. This is classical control of a redundant arm~\cite{woolfrey}, with pain as the weight of each joint.

Fig.~\ref{fig:robots} shows the result. We did not program how to limp or how to hold the arm. Both follow from the cost of pain.

\section{Experiments}
We ask four questions. Does a robot with a pain policy get further before a joint fails? Does the gain really come from the pain signal? What happens in the robot when two failures act together? And what does pain tolerance change?

\subsection{Setup}
\textbf{The task.} The walking robots walk straight on at 0.3 to 0.7~m/s, on changing friction, with extra mass, and get kicks. The arms move the hand to a new place every 4~s, often with an unknown load. In each run one joint is weak, from the start or after some seconds. The other joints are healthy at first, but they can fail too, for example when they take over too much work.

\textbf{The measure.} A run ends when the first joint fails, when the robot falls or collides, or after 320~s. We measure the distance until then. For the arms, we add up the distances between the places that the hand has reached.

\textbf{The policies.} We compare three policies for each robot.
\begin{itemize}
\item The \emph{normal policy} does its task and does not care about the load on its joints.
\item The \emph{always gentle} policy gets no pain signal either, but it was made to keep the load on all joints low at any time. The load cannot be zero, because the robot still has to carry its weight and to do its task. But hard steps, sudden movements and tiring postures can be avoided. This is what one would do without knowing which joint is weak. It has a price: the two humanoids keep the ordered speed less exactly than with the normal policy (mean error 0.04 instead of 0.02~m/s). And the weak joint gets no more protection than all the others.
\item The \emph{pain policy} gets dull pain and sharp pain of every joint. Pain tolerance is 0.
\end{itemize}

\textbf{The runs.} For each failure model we prepared 24 cases. A case fixes the weak joint, the ordered speed and the random disturbances, and all policies get the same cases. The learned pain policies were trained three times, the others once. All tests run in MuJoCo~\cite{mujoco}. The more than 5000 runs are public.

\subsection{Does the robot get further?}
Yes, all six robots get furthest with the pain policy (Table~\ref{tab:main}). They get 4 to 6 times as far as with the normal policy and 1.3 to 2.5 times as far as with the always gentle policy.

Table~\ref{tab:map} shows each failure model separately. Six robots and eight failure models give 48 comparisons between the pain policy and the always gentle policy. In 47 of them the pain policy gets further on average. In 35 the difference is too large to be explained by chance (confidence 0.95). In no comparison is the always gentle policy clearly better.

The four walking robots gain most with overheating, a failure that they have never met in the training. With a badly cooled motor, the always gentle G1 walks 22~m on average until the motor switches off or the run ends, the G1 with pain walks 124~m. Being a little careful with all joints does not help a motor that needs rest. The policy does not know that the motor is hot. It only knows that this joint hurts, and this is enough.

The pain policy has its price too. The G1 keeps the ordered speed a little less exactly than with the always gentle policy (mean error 0.054 instead of 0.044~m/s), and the hand of the Franka ends 14~mm from its target on average instead of 1~mm. In addition, the healthy joints have to work more, as the example in Section~\ref{sec:example} shows.

\subsection{Does the gain come from the pain signal?}
The pain policy differs from the other two in two ways: it gets the pain signal, and it was made in another way. Perhaps it only found a better way to move, and the signal is not needed. We can check this by taking the signal away. We repeat all runs with the same pain policies and the same failures, but the pain inputs are always zero. The joints get weak as before, and the robot does not notice it.

The column ``signal off'' of Table~\ref{tab:main} shows the result. The G1 gets only 34~m far, instead of 98~m with the signal. The other robots also lose a large part of their distance, and none of them is clearly better than the always gentle policy any more. So a better way to move does not explain the gain. The robot gets further because it knows where it hurts.

\subsection{Example: damage and fatigue at the same time}\label{sec:example}
\begin{figure}[t]
\centering
\begin{tikzpicture}
\pgfplotsset{every axis/.append style={width=\columnwidth,height=3.5cm,xmin=5,xmax=80,tick label style={font=\scriptsize},label style={font=\scriptsize},title style={font=\scriptsize,yshift=-1.5mm},axis lines=left,ytick align=outside,xtick align=outside,every axis plot/.append style={line width=1.1pt}}}
\tikzset{num/.style={circle,draw=nnormal,text=nnormal,fill=white,inner sep=.8pt,font=\tiny}}
\begin{axis}[name=a,title={Left ankle, damaged after 20 s},ymin=0,ymax=0.82,ytick={0,0.3,0.6},ylabel={pain},xticklabels={}]
\addplot[ngentle] coordinates {(5.6,0)(20.0,0)(20.8,0.600)(79.2,0.600)};
\addplot[npain,dashed] coordinates {(5.6,0.058)(12.0,0.058)(20.0,0.057)(20.8,0.352)(21.6,0.181)(22.4,0.115)(23.2,0.085)(24.0,0.079)(26.4,0.076)(29.6,0.080)(34.4,0.087)(39.2,0.091)(45.6,0.095)(53.6,0.097)(61.6,0.095)(71.2,0.095)(79.2,0.094)};
\node[ngentle,font=\scriptsize,anchor=south east] at (axis cs:80,0.60) {dull pain};
\node[npain,font=\scriptsize,anchor=south east] at (axis cs:80,0.10) {sharp pain};
\node[num] at (axis cs:17.6,0.48) {1};
\node[num] at (axis cs:25.6,0.22) {2};
\end{axis}
\begin{axis}[at={(a.below south west)},anchor=above north west,yshift=-1mm,height=3.9cm,title={Right hip, healthy},ymin=0,ymax=0.36,ytick={0,0.15,0.3},ylabel={pain},xlabel={time, s}]
\addplot[ngentle] coordinates {(5.6,0)(22.4,0.000)(24.0,0.003)(26.4,0.016)(29.6,0.044)(32.8,0.077)(36.0,0.109)(39.2,0.138)(42.4,0.161)(45.6,0.178)(50.4,0.197)(55.2,0.208)(60.0,0.214)(66.4,0.218)(72.8,0.219)(79.2,0.219)};
\addplot[npain,dashed] coordinates {(5.6,0.050)(12.0,0.050)(20.0,0.052)(20.8,0.098)(21.6,0.163)(22.4,0.170)(24.0,0.167)(26.4,0.172)(29.6,0.182)(34.4,0.200)(39.2,0.214)(44.0,0.227)(50.4,0.240)(56.8,0.246)(63.2,0.249)(71.2,0.251)(79.2,0.252)};
\node[npain,font=\scriptsize,anchor=south east] at (axis cs:80,0.26) {sharp pain};
\node[ngentle,font=\scriptsize,anchor=north east] at (axis cs:80,0.21) {dull pain};
\node[num] at (axis cs:17.6,0.14) {3};
\node[num] at (axis cs:36.5,0.062) {4};
\end{axis}
\end{tikzpicture}
\caption{Dull pain and sharp pain of two joints of the G1. The numbers mark the four steps in the text. Mean of six runs (three trainings, two starts). Fatigue runs 30 times faster than in reality.}
\label{fig:interplay}
\end{figure}
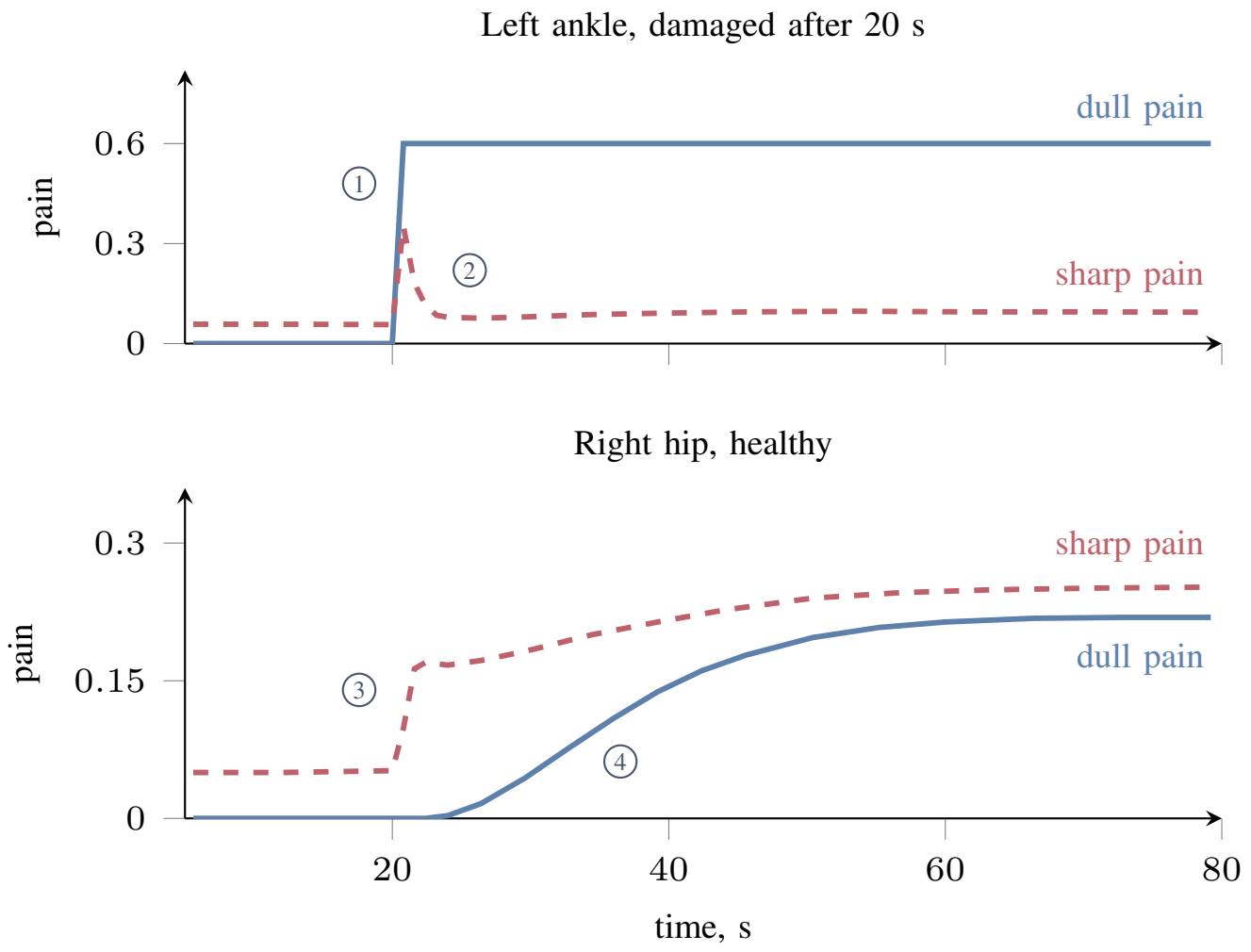
The distances show that the pain policy works, but not how. Fig.~\ref{fig:interplay} shows a scenario in which we can follow the two signals step by step. The G1 walks at 0.5~m/s, and all its joints get tired when they work hard. After 20~s we damage its left knee and its left ankle. We look at the left ankle, which is now weak, and at the right hip, which is healthy.

\textbf{Step 1: the ankle is damaged.} The ankle loses 0.6 of its reserve, so its dull pain jumps to 0.6. It stays there, because the damage does not go away. The robot still walks as before, but this walk is now too hard for the weak ankle. So its sharp pain jumps as well.

\textbf{Step 2: the robot responds.} The policy takes load off the ankle. Within about four seconds the sharp pain is almost as low as before the damage. The dull pain remains and tells the robot that it must not go back to its old walk. When we switch the pain signal off, this response is missing, and the sharp pain stays high until the end.

\textbf{Step 3: another joint takes over.} The robot still has the same weight, so other joints must do the work of the ankle. The right hip is one of them. It works harder than before, and its sharp pain rises.

\textbf{Step 4: this joint gets tired.} After some time under the higher load, the hip gets tired, and its dull pain grows as well. Now the robot has two joints that need care, one because of damage and one because of fatigue. The policy does not have to know this difference. It shares the load between joints that hurt more and joints that hurt less. About 40~s after the damage all signals level out, and the robot goes on walking.

The example also shows the price of protection: the load does not disappear, it moves to healthy joints. In our tests a healthy joint is the first to fail more often with the pain policy than with the always gentle policy.

\subsection{What does pain tolerance change?}
In all runs so far the tolerance was 0, so the robots protected their joints as much as they could. Now we let the high-level controller raise it. We strongly damage several joints of each walking robot, order a speed of 1~m/s, and repeat the walk with different values of $\kappa$.

With low tolerance the robots spare the damaged joints and walk slower than ordered. With higher tolerance all four robots walk faster and come closer to the ordered speed. The price is less protection: the damaged joints of the two humanoids wear faster, the more pain the robot accepts. For the two four-legged robots we did not see a clear change of the wear.

So the high-level controller can choose. On a normal day it keeps the tolerance low and saves the joints. When the mission is urgent, it raises the tolerance and accepts that they wear out earlier. The policy is the same in both cases and does not have to be trained again.

\section{Limits and Next Steps}
All results are from simulation. Tests on real robots are next. In our tests the failure models know the state of each joint, only for growing damage it is estimated from a noisy signal. On a real robot, the weak joint has to be found first, and this is a problem of its own. We chose the strength of the damage and the speed of the failures, so the distances compare policies and do not predict the life of a robot. We tested one combination of failures, damage and fatigue. We compare with two simple policies, not with controllers that were made for one failure. For this one failure, such a controller may be better than ours.

\section{Conclusion}
Pain can be a common interface between failure models and robot policies. Two signals per joint, dull pain and sharp pain, were enough for eight failure models, six robots and three methods to make a controller. Pain tolerance lets a high-level controller decide during the mission how much the task is worth.

The interface makes the work of others easier to connect. Someone who has a model of a new failure translates it into dull pain and sharp pain, and can use it with every pain policy that exists. Someone who has a new robot builds one pain policy for it, and can use it with every failure model that exists. Our models, policies and tests are public, and we invite others to add their own: \url{https://github.com/SafeAutonomousIntelligence/pain-policy}.

\bibliographystyle{IEEEtran}
\renewcommand{\IEEEbibitemsep}{0pt}
{\let\footnotesize\scriptsize\bibliography{refs}}
\end{document}